\documentclass[cameraready]{ieeeconf}

\usepackage{amsmath}
\usepackage{amssymb}
\usepackage{booktabs}
\usepackage{graphicx}
\usepackage{url}
\usepackage{float}

\begin{document}

\title{AniRefine: Anime Matting as Contour Estimation and Analytic Coverage Rendering}

\addauthor{Yikang Qiao}{1}
\addauthor{Haoyang Luo}{2}
\addauthor{Haotian Su}{3}
\addauthor{Pan Luo}{1}
\addauthor{Xiang Gong}{1}
\addauthor{Yong Liu}{1}
\addauthorbreak{Duan Huang}{1}
\addauthor{Ling Zhang}{1}
\addaffiliation{1}{Central South University}
\addaffiliation{2}{ShanghaiTech University}
\addaffiliationbreak{3}{University of Electronic Science and Technology of China}
\thanks{Corresponding authors: Duan Huang and Ling Zhang.}

\maketitle

\hypersetup{
  pdftitle={AniRefine: Anime Matting as Contour Estimation and Analytic Coverage Rendering},
  pdfauthor={Yikang Qiao, Haoyang Luo, Haotian Su, Pan Luo, Xiang Gong, Yong Liu, Duan Huang, Ling Zhang}
}

\begin{abstract}
Extracting alpha mattes is a common task in anime production and editing.
Existing methods typically estimate alpha directly using large
networks, overlooking the distinctive structure of anime mattes.
Analysis of ground-truth alpha mattes reveals a \emph{cel-coverage law}:
anime alpha can be largely characterised by a binary silhouette
and a narrow coverage transition governed by the signed distance
to the contour.
This relationship is substantially stronger in anime images
than in natural photographs.
We propose AniRefine, which estimates contours, renders alpha
analytically, accepts alpha estimates from local colours when
reconstruction residuals are small, and selectively refines uncertain
regions under a coverage budget.
On ToonOut, AniRefine achieves Boundary SAD of $0.1414$, Boundary IoU
of $0.7928$, and MAD of $0.00941$ with $5.16$ million parameters.
Boundary SAD changes by only $2\%$ on an independent collection
created by artists.
These results highlight the value of modelling coverage for efficient
anime matting.
\end{abstract}

\begin{IEEEkeywords}
anime matting, alpha matting, background removal, coverage rendering, efficient inference
\end{IEEEkeywords}

% ---------------------------------------------------------------------------
\section{Introduction}
\label{sec:intro}

Anime images are typically produced by compositing characters, objects,
and backgrounds drawn on separate layers.
Recovering accurate alpha mattes is essential for image editing, layer
extraction, and recomposition, yet often requires manual intervention.
Recent advances in image segmentation and matting have achieved
substantial progress on natural images.
Dichotomous image segmentation targets precise object
boundaries~\cite{dis2022}.
U$^2$-Net adopts a nested U-shaped architecture for salient object
detection~\cite{u2net2020}.
BiRefNet improves segmentation at high resolutions through bilateral
references~\cite{birefnet2024}.
MODNet enables real-time portrait matting without a
trimap~\cite{modnet2020}.
RVM exploits temporal information for video matting~\cite{rvm2022}.
ViTMatte employs vision transformers for alpha estimation~\cite{vitmatte2023}.
SAM enables promptable segmentation of arbitrary objects~\cite{sam2023}.
ToonOut adapts existing models to the anime domain~\cite{toonout2025}.
Nevertheless, many matting methods treat alpha as a physical
transparency field, whereas intermediate alpha values in anime
predominantly arise from partial pixel coverage along drawn contours.

% ---------------------------------------------------------------------------
% Fig. 1 -- single-column teaser (Input | Ours), top of page 1's right column.
% Defined here, mid-way down page 1's left column, so the [!t] float takes the
% top of the next column (right column of page 1), as in the ICME3 reference.
% The full 4-column comparison (with baseline and GT) is in the supplement (Fig. S1).
% ---------------------------------------------------------------------------
\begin{figure}[!t]
\centering
\includegraphics[width=\columnwidth]{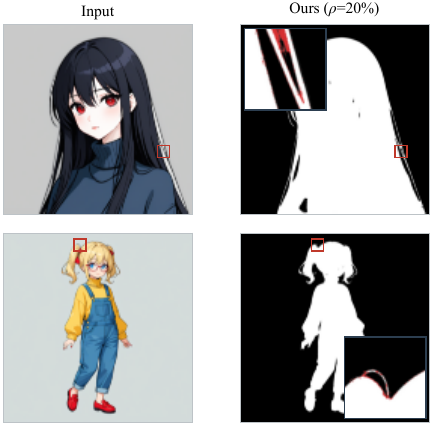}
\caption{Two ToonOut test images. Each cell shows the alpha matte. The red box marks a $128$ px
window, enlarged in the corner of the method cell, where red pixels have
$|\alpha-\alpha_{\mathrm{gt}}|>0.2$.}
\label{fig:qual}
\end{figure}

% ---------------------------------------------------------------------------
% Fig. 2 -- mechanism overview (author's artwork, provided 2026-12-23).
% Defined here on page 1 so the figure* lands at the top of page 2.
% ---------------------------------------------------------------------------
\begin{figure*}[!t]
\centering
\includegraphics[width=0.96\textwidth]{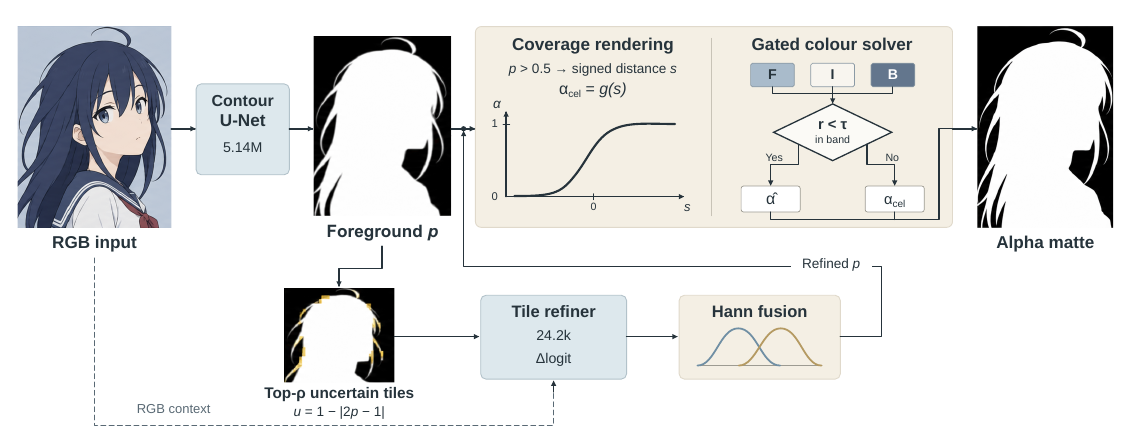}
\caption{Overview of AniRefine. A lightweight U-Net estimates the foreground probability, from which the contour is extracted for analytic coverage rendering. A colour solver corrects alpha according to the reconstruction residual. Uncertain regions are refined under a prescribed coverage budget $\rho$, followed by Hann fusion and repeated application of the renderer and colour solver.}
\label{fig:mechanism}
\end{figure*}

To investigate this distinction, we analyse ground-truth alpha mattes
of anime images across datasets.
Only $0.86\%$ of all pixels have intermediate alpha values ($0<\alpha<1$), of which
$93.8\%$ lie within two pixels of the silhouette boundary.
Within this region, the signed distance to the contour alone explains
$92\%$ of the variance in alpha.
These findings suggest that anime alpha can be largely characterised
by a binary silhouette and a narrow coverage transition, motivating
its formulation as contour estimation followed by analytic coverage
rendering.

Classical matting estimates alpha from local colour
relationships~\cite{levin2008closed}.
Deep image matting learns alpha from images and
trimaps~\cite{deepmatting2017}.
IndexNet learns sampling indices to preserve spatial
details~\cite{indexnet2019}.
Guided contextual attention propagates features from known to unknown
regions~\cite{gca2020}.
FBA matting jointly estimates foreground, background, and
alpha~\cite{fbamatting2020}.
PP-Matting improves trimap-free matting through a detail
branch~\cite{ppmatting2022}.
Background matting uses an additional background
image~\cite{bgmatting2020}.
Guided filtering provides edge-aware refinement of alpha
mattes~\cite{guidedfilter2013}.
An open-source anime segmenter provides a dedicated baseline for
anime images~\cite{skytnt}.
Coarse-to-fine matting employs confidence trimaps to guide
refinement~\cite{ben2025}.
Budget-aware matting selects network paths under computational
constraints~\cite{pam2025}.
Despite their advances in estimation and refinement, these methods
do not explicitly exploit the relationship between contour geometry
and pixel coverage observed in anime images.

We propose AniRefine based on this observation.
A network with $5.14$ M parameters estimates the contour at a resolution
of $512 \times 512$, from which alpha is rendered using a coverage
function fitted to empirical data.
A colour solver requiring no training corrects alpha within the
boundary region when the reconstruction residual is sufficiently small.
A lightweight refiner updates contour logits in uncertain tiles selected
under a prescribed coverage budget $\rho$, followed by Hann fusion and
analytic rendering.
Figure~\ref{fig:qual} illustrates the resulting matte quality.
On ToonOut, AniRefine ($\rho{=}20\%$) achieves Boundary SAD of $0.1414$,
Boundary IoU of $0.7928$, and MAD of $0.00941$, outperforming all
compared methods on these metrics with only $5.16$ M parameters and
$287.8$ GFLOPs per image.
Our contributions are:

{\tolerance=3000\relax
\begin{itemize}
\setlength{\itemsep}{0pt}
\setlength{\topsep}{2pt}
\setlength{\parsep}{0pt}

\item We establish a \emph{cel-coverage law} through analysis of four
independently annotated sources.

\item We formulate anime matting as contour estimation and analytic
coverage rendering, incorporating residual-based colour correction
and selective refinement with only $24.2$k additional parameters.

\item We evaluate AniRefine against seven configurations on ToonOut
and demonstrate its generalisation to an independent collection
created by artists, with only a $2\%$ change in Boundary SAD.
\end{itemize}\par}

% ---------------------------------------------------------------------------
\section{Method}
\label{sec:method}

AniRefine consists of four components: contour estimation, analytic coverage rendering, colour correction, and selective refinement.
A lightweight network first estimates the foreground probability at a resolution of $512 \times 512$. The coverage renderer converts the signed distance to the predicted contour into alpha values, which are further corrected by a colour solver according to local reconstruction residuals. A refinement network then processes uncertain regions under a prescribed coverage budget $\rho$. The refined probability map is subsequently processed by the same coverage renderer and colour solver.

\subsection{The cel-coverage law}
\label{ssec:law}

\begin{figure*}[!t]
\centering
\includegraphics[width=0.96\textwidth]{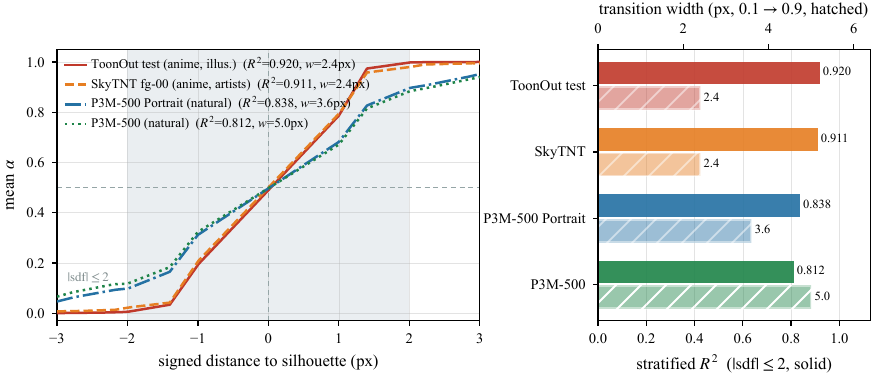}
\caption{The cel-coverage law. Mean alpha as a function of the signed distance to the
silhouette. Natural photographs obey the same relation far more loosely and $1.5$--$2\times$ more widely.}
\label{fig:law}
\end{figure*}

Let $\alpha\in[0,1]^{H\times W}$ be the ground-truth matte and let
$M=\{x:\alpha_x>0.5\}$ be its silhouette. For every pixel $x$ we compute the signed
distance
\begin{equation}
s(x)=d_{\mathrm{in}}(x)\,\mathbb{1}[x\in M]-d_{\mathrm{out}}(x)\,\mathbb{1}[x\notin M],
\end{equation}
where $d_{\mathrm{in}},d_{\mathrm{out}}$ are Euclidean distances to the boundary of $M$.
We hypothesise that alpha in anime images can be approximated by a non-decreasing
function of the signed distance $s$:
\begin{equation}
\alpha(x)\approx g\bigl(s(x)\bigr),\qquad g:\mathbb{R}\to[0,1],
\label{eq:law}
\end{equation}
where $g$ is non-decreasing and describes how the pixel coverage changes across the
silhouette boundary.
We test Eq.~(\ref{eq:law}) by binning $s$ at $0.1$ px over $[-4,4]$. With $n_b$ and
$v_b$ the count and the alpha variance of bin $b$, and $N$ and $v$ the totals over the
band $|s|\le2$, the \emph{stratified} coefficient of determination is
\begin{equation}
R^2_{\mathrm{strat}}=1-\frac{\sum_{b:\,|s_b|\le2} n_b\,v_b}{N\,v},
\label{eq:r2}
\end{equation}
which quantifies the proportion of alpha variance explained by the signed distance to
the contour within the boundary region.
We further quantify the coverage transition by measuring the
distance between the positions where the mean alpha profile
reaches $0.1$ and $0.9$.
The same measurement procedure is applied to all four sources
to ensure consistent comparison.
Figure~\ref{fig:law} reports four independently annotated sources. The first is the
ToonOut test split~\cite{toonoutdata2025}. The second is an artist-made anime
collection. The last two are the portrait and non-portrait halves of
P3M-500~\cite{p3m2022}. The two anime sources exhibit highly consistent coverage
profiles: stratified $R^2$ of $0.920$ and $0.911$ with an identical $2.40$ px transition
width. Since the two anime sources differ in origin (illustration benchmark and
artist-drawn alpha), this suggests that the ramp is a property of the drawing
process rather than of one dataset. In contrast, the natural sources have lower $R^2$
values ($0.838$, $0.812$) and wider transitions ($3.60$, $5.00$ px): at $2$ px outside
the silhouette, the mean alpha is $0.006$ on ToonOut and $0.023$ on SkyTNT, against
$0.098$ on P3M-500 portrait and $0.118$ on P3M-500 non-portrait. These results indicate
that anime alpha is more strongly constrained by contour geometry than alpha in natural
images. Consequently, estimating the underlying contour and analytically modelling its
coverage transition provides an efficient alternative to direct alpha regression. The
quantity to be predicted is not a free field but one narrow monotone ramp attached to a
contour. Since the stratified $R^2$ is $0.92$, errors of the coarse stage are dominated
by contour placement: once $s$ is right, the alpha value is almost fixed.

\subsection{Contour network}

The contour estimation network adopts a U-Net architecture with $5.14$ M parameters.
Given an RGB image resized to $512\times512$ and normalised using ImageNet statistics,
the network predicts a foreground probability map, which is subsequently upsampled to
the original image resolution using bilinear interpolation. It is trained on the ToonOut
training split with the objective
\begin{equation}
\mathcal{L}=\mathrm{BCE}(\ell,y)+1-\frac{2\sum_x\sigma(\ell_x)\,y_x+\epsilon}{\sum_x\sigma(\ell_x)+\sum_x y_x+\epsilon},
\label{eq:dice}
\end{equation}
where $y$ denotes the binary silhouette obtained from the ground-truth alpha matte and
$\sigma(\ell)$ denotes the predicted foreground probability. The network is optimised
using AdamW with a cosine learning rate schedule and a batch size of $16$ in bfloat16
precision. The network requires limited capacity because it estimates the
underlying contour rather than directly modelling intermediate alpha values, which are
subsequently obtained through analytic coverage rendering. We additionally train the
same architecture to regress alpha directly. Its sigmoid output is thresholded at $0.5$
and passed through the same renderer and solver, and the resulting Boundary SAD differs
by only $1.3\%$ ($0.2055$ against $0.2028$), suggesting that the analytic stages account
for a substantial part of the observed improvement.

\subsection{Analytic coverage rendering}
\label{ssec:cel}

Given the predicted foreground probability $p(x)$, we obtain a binary silhouette
$M=\{x:p(x)>0.5\}$; the signed distance $s(x)$ to its boundary is then computed, and the
alpha matte is rendered as
\begin{equation}
\alpha_{\mathrm{cel}}(x)=g\bigl(s(x)\bigr),
\end{equation}
where $g$ is represented by a lookup table of $81$ bins over $s\in[-4,4]$, constructed
from the ground-truth alpha mattes of the ToonOut validation split. The table is made non decreasing by a cumulative
maximum, and $|s|>4$ is saturated to $0$ or $1$. It turns a binary silhouette into an
anti-aliased matte with the correct ramp width, making the value and location of alpha accurate.

\begin{table*}[!t]
\centering
\caption{Main comparison on the ToonOut test split. GFLOPs are measured
per image at each method's own operating point. Best in bold.}
\label{tab:main}
\small
\setlength{\tabcolsep}{5pt}
\begin{tabular*}{\textwidth}{@{\extracolsep{\fill}}lccccccc@{}}
\toprule
Method & Params & GFLOPs & B-SAD$\downarrow$ & B-IoU$\uparrow$ & thin-rec$\uparrow$ & MAD$\downarrow$ \\
\midrule
BiRefNet      & 220.2M  & 2361.8 & 0.1911 & 0.7535 & 0.9076 & 0.01405 \\
BiRefNet-lite @$2048^2$           & 44.3M   & 1851.2 & 0.1557 & 0.7680 & \textbf{0.9132} & 0.02009 \\
BiRefNet-lite @$1024^2$           & 44.3M   & 468.8  & 0.1724 & 0.7598 & 0.8659 & 0.01369 \\
BiRefNet-lite @$512^2$            & 44.3M   & 120.9  & 0.2893 & 0.5917 & 0.7374 & 0.01654 \\
ISNet-Anime         & 44.1M   & 319.3  & 0.2526 & 0.5980 & 0.6560 & 0.01684 \\
MODNet          & 6.5M    & 30.9   & 0.2823 & 0.5660 & 0.7139 & 0.04984 \\
RVM                & 3.75M   & 16.4   & 0.3347 & 0.3744 & 0.4392 & 0.18637 \\
\midrule
Ours ($\rho{=}0$)                 & 5.14M   & 91.2   & 0.2028 & 0.7070 & 0.8855 & 0.01099 \\
Ours ($\rho{=}10\%$)              & 5.16M   & 179.1 & 0.1606 & 0.7624 & 0.8869 & 0.00980 \\
Ours ($\rho{=}20\%$)              & 5.16M   & 287.8 & \textbf{0.1414} & \textbf{0.7928} & 0.8928 & \textbf{0.00941} \\
\bottomrule
\end{tabular*}
\end{table*}

\subsection{Gated flat colour solver}
\label{ssec:solver}

Analytic coverage rendering estimates alpha from contour geometry without explicitly
considering local colour information. In regions where the foreground and background
colours are approximately uniform (the dominant case in cel-shaded art), alpha can be
estimated directly from the image compositing equation. Let $I$ denote the observed pixel
colour, and let $F$ and $B$ denote the local foreground and background colours,
respectively. Both are estimated as masked box filter means (kernel $15$) inside eroded
foreground and background regions:
\begin{align}
\hat\alpha(x)&=\frac{(I-B)\cdot(F-B)}{\lVert F-B\rVert^2},\\
r(x)&=\tfrac{1}{3}\sum_{c}\bigl|I_c-(\hat\alpha F_c+(1-\hat\alpha)B_c)\bigr| .
\end{align}
We add $\epsilon=10^{-6}$ to the denominator and clip $\hat\alpha$ to $[0,1]$. To ensure
the reliability of the colour estimate, we accept $\hat\alpha$ only inside a boundary
band of $3$ px on each side of the contour and only when the residual is below a
threshold $\tau$. The resulting alpha is defined as
\begin{equation}
\alpha(x)=
\begin{cases}
\hat\alpha(x), & x\in\Omega_b,\ r(x)<\tau,\\
\alpha_{\mathrm{cel}}(x), & \text{otherwise},
\end{cases}
\end{equation}
where $\Omega_b$ denotes the boundary region and $\tau=10$ is measured on the $0$--$255$
colour scale.

\subsection{Refinement under a coverage budget}

To reduce errors caused by limited prediction resolution, we selectively refine regions
with high uncertainty. Given the predicted foreground probability $p(x)$, pixel
uncertainty is defined as
\begin{equation}
u(x)=1-|2p(x)-1|.
\end{equation}
Each $64\times64$ tile $T_k$ is assigned the uncertainty score
$q_k=\max_{x\in T_k}u(x)$, and tiles are kept in decreasing score order until their
union covers a fraction $\rho$ of the image. A $24.2$k-parameter convolutional refiner
reads a $128^2$ context (RGB, foreground probability, signed distance, black-hat line
response) and predicts a residual $\Delta\ell_k$ in logit space, which is added to the
logit of the coarse foreground probability: $p_k(x)=\sigma\bigl(\ell(x)+\Delta\ell_k(x)\bigr)$.
The output layer is initialised to zero so that the refiner preserves the coarse
prediction at initialisation. Unlike direct refinement of alpha values, refinement in logit space
preserves the separation between contour estimation and coverage
rendering.
The refined foreground probability determines the updated silhouette,
while the coverage renderer consistently models the corresponding
alpha transition. With $h_k$ the separable Hann window of tile $k$, the
fused map is
\begin{equation}
\tilde p(x)=
\begin{cases}
\dfrac{\sum_k h_k(x)\,p_k(x)}{\sum_k h_k(x)}, & \sum_k h_k(x)>0,\\[4pt]
p(x), & \text{otherwise}.
\end{cases}
\label{eq:fusion}
\end{equation}
Tiles are laid on a $50\%$-overlapping grid. The total area of the selected tiles is
$K\cdot64^2/(H W)$, about twice the union coverage $\rho$ (a coverage budget of $10\%$
corresponds to a total tile area of $19.5\%$ of the image). The fused probability is
then passed through the frozen renderer and solver of Secs.~\ref{ssec:cel}
and~\ref{ssec:solver}.

% ---------------------------------------------------------------------------
\section{Experimental Setup}
\label{sec:exp}

\subsection{Data and metrics}

All quantitative results use the official ToonOut test split, over six
categories (action, emotion, factory images, items, pose, reference images), each with an annotated alpha matte. For cross dataset generalization
(Sec.~\ref{sec:cross}) we use an independent artist made anime
collection.

We report local boundary and thin structure metrics. \textbf{Boundary SAD} (B-SAD) is the mean absolute alpha
error over the $2$ px band around the ground-truth silhouette. \textbf{Boundary IoU}
(B-IoU) is the IoU of the thresholded prediction and ground truth restricted to that
band. \textbf{Thin structure recall} is the fraction of ground-truth foreground pixels
whose local half-width is at most $2$ px that the prediction keeps as foreground.
\textbf{MAD} is the mean absolute alpha error over all pixels. Every method is run at its
own operating resolution, its soft output is resized bilinearly to native resolution, so the
same ruler is applied to binary segmenters and to matting models. Other implementation details and additional diagnostics are given in the supplementary material.

\subsection{Baseline}

We run BiRefNet
at $1024^2$ and BiRefNet-lite at $512^2$, $1024^2$ and $2048^2$. We
also run the anime-specific ISNet-Anime segmenter. MODNet is a
trimap-free portrait matting model. RVM is a video matting
model. All run with their authors' released weights, and each uses the preprocessing of its own inference script. For our method we report $\rho{=}0$ (coarse stage only), $\rho{=}10\%$ and $\rho{=}20\%$.

% ---------------------------------------------------------------------------
\section{Results}
\label{sec:results}

\subsection{Main comparison}

As table~\ref{tab:main} shows, AniRefine at $\rho{=}20\%$ obtains the best
Boundary SAD, Boundary IoU and MAD of all compared methods with $5.16$ M parameters,
including the anime-specific ISNet-Anime, which has $8.6\times$ more parameters and
$1.1\times$ the compute yet scores $0.2526$ B-SAD and $0.6560$ thin-recall. At
$\rho{=}10\%$ our method already beats BiRefNet-lite at $1024^2$ on B-SAD and B-IoU with
$0.38\times$ its compute. On the full image MAD the margin is larger: $0.00941$
against $0.01369$ for BiRefNet-lite at $1024^2$ and $0.01405$ for the full BiRefNet,
a factor of $1.5$. Within a $300$ GFLOPs budget our $\rho{=}20\%$ configuration also
holds the highest thin structure recall. The $2048^2$ model's lead to $0.9132$ costs
$6.4\times$ our compute.

\subsection{Budget sweep}

\begin{figure}[!t]
\centering
\includegraphics[width=\columnwidth]{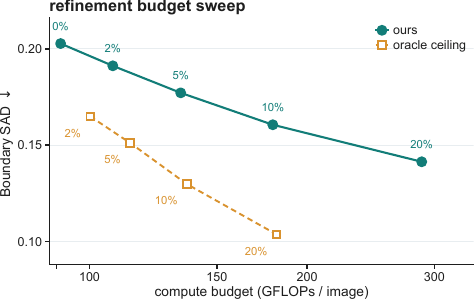}
\caption{Refinement budget sweep. The score obtained when the selected tiles are repaired perfectly and passed through the
frozen renderer and solver.}
\label{fig:sweep}
\end{figure}

Figure~\ref{fig:sweep} illustrates the balance between matting
accuracy and computational cost under different refinement budgets,
together with an oracle reference obtained by replacing the predicted
contours within selected tiles with ground-truth contours before
applying the fixed renderer and colour solver.
The initial refinement budget of $2\%$ reduces B-SAD by $0.0116$
with only a $3.66\%$ increase in computational cost.
Thin structure recall remains relatively stable across all budgets
($0.8848$--$0.8928$), suggesting that refinement primarily improves
alpha estimation near contours, not recovering additional
thin structures.

At the four refinement budgets, our method achieves $30.6\%$,
$49.6\%$, $57.8\%$, and $61.9\%$ of the improvements attained by
the oracle, respectively, indicating considerable potential for
improving tile selection and refinement.
The oracle uses non-overlapping tiles, whereas our method adopts
$50\%$ overlap to ensure smooth fusion.
Under the same computational cost per refined pixel, this difference
accounts for the lower computational cost of the oracle at equivalent
coverage budgets.
At $\rho{=}20\%$, the oracle achieves a B-SAD of $0.1037$, compared
with $0.1414$ for our method.
This remaining gap suggests that improving the refinement mechanism
may be more effective than further increasing the coverage budget.

\subsection{Ablation}

Table~\ref{tab:ablation} isolates the components. Predicting a
contour and using it directly as a binary matte leaves MAD at $0.02924$. The analytic
coverage renderer cuts MAD by $61\%$ to $0.01150$ while leaving B-IoU essentially
unchanged ($0.6741\to0.6732$), indicating that it improves alpha estimation without
substantially altering the predicted contour. The gated flat colour solver
then improves both B-SAD ($0.2346\to0.2028$) and B-IoU ($0.6732\to0.7070$). Adding the
budgeted refinement at $\rho{=}10\%$ lowers B-SAD and MAD further. The table also
identifies where the two training-free stages matter more than the trained refiner: the
renderer alone lowers MAD by a factor of $2.5$, while the refiner at $10\%$ coverage
changes B-SAD by $0.042$.

\begin{table}[!t]
\centering
\caption{Component ablation on the ToonOut test split.}
\label{tab:ablation}
\small
\setlength{\tabcolsep}{3pt}
\begin{tabular*}{\columnwidth}{@{\extracolsep{\fill}}lcccc@{}}
\toprule
Configuration & B-SAD$\downarrow$ & B-IoU$\uparrow$ & thin$\uparrow$ & MAD$\downarrow$ \\
\midrule
Contour only (binary)       & 0.2612 & 0.6741 & 0.8987 & 0.02924 \\
\;+ coverage renderer       & 0.2346 & 0.6732 & 0.9021 & 0.01150 \\
\;+ gated solver            & 0.2028 & 0.7070 & 0.8855 & 0.01099 \\
\;+ refinement ($\rho{=}10\%$) & \textbf{0.1606} & \textbf{0.7624} & 0.8869 & \textbf{0.00980} \\
\bottomrule
\end{tabular*}
\end{table}

\subsection{Cost}
\label{ssec:cost}

\begin{figure*}[!t]
\centering
\includegraphics[width=0.92\textwidth]{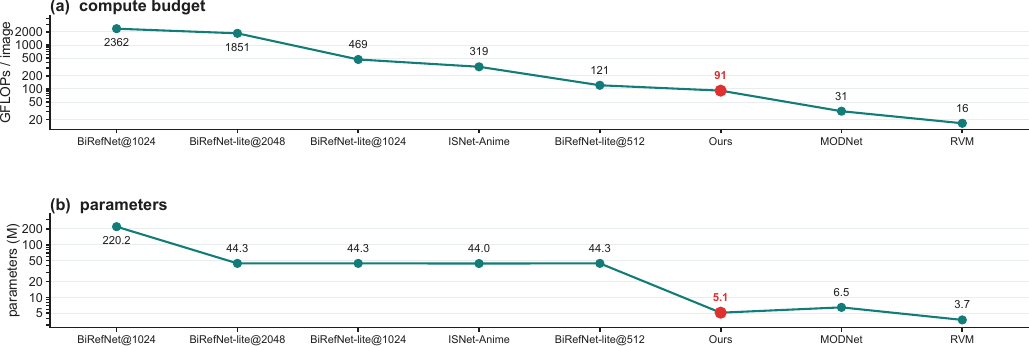}
\caption{Cost per method, ordered by compute: (a) GFLOPs per image and (b) parameters.
Each method is drawn at its lowest-cost configuration for ours and its released
configuration for the others.}
\label{fig:cost}
\end{figure*}

Figure~\ref{fig:cost} compares the cost of every method. Our
operating point uses $91.2$ GFLOPs and $5.14$ M parameters, $5.1\times$ less compute and
$8.6\times$ fewer parameters than BiRefNet-lite at $1024^2$, and slightly less compute
than the same model at $512^2$. Only MODNet and RVM are cheaper, and both are far less
accurate (Table~\ref{tab:main}). MODNet uses $30.9$ GFLOPs and $6.5$ M parameters, but
its B-SAD is $0.2823$, twice ours.

\subsection{Cross dataset generalization}
\label{sec:cross}

We test whether the method follows the \emph{structure} of anime alpha instead of the style of one dataset. Training on ToonOut and evaluating on an independent artist made collection, B-SAD changes by only $2\%$ for the coarse stage
and $11\%$ for $\rho{=}10\%$, whereas the compared baselines move by $19$--$24\%$
(Table~\ref{tab:cross}). The absolute numbers also favour us at the same resolution,
$\rho{=}0$ reaches $0.1992$ B-SAD against $0.2353$ for BiRefNet-lite at $512^2$, and
$\rho{=}20\%$ reaches $0.1660$, a $29.4\%$ improvement over that baseline. On the artist collection our $\rho{=}20\%$ configuration also beats BiRefNet-lite at $512^2$ on B-IoU ($0.7221$ against $0.6627$).

\begin{table}[!t]
\centering
\caption{Cross dataset generalization. ``Change'' is the
magnitude of the relative B-SAD difference between the two sets.}
\label{tab:cross}
\small
\setlength{\tabcolsep}{3.5pt}
\begin{tabular*}{\columnwidth}{@{\extracolsep{\fill}}lccc@{}}
\toprule
& \multicolumn{2}{c}{B-SAD$\downarrow$} & \\
\cmidrule(lr){2-3}
Method & ToonOut & Cross & Change \\
\midrule
BiRefNet-lite @$512^2$  & 0.2893 & 0.2353 & 19\% \\
BiRefNet-lite @$1024^2$ & 0.1724 & 0.1315 & 24\% \\
\midrule
Ours ($\rho{=}0$)       & 0.2028 & 0.1992 & \textbf{2\%} \\
Ours ($\rho{=}10\%$)    & \textbf{0.1606} & \textbf{0.1787} & 11\% \\
\bottomrule
\end{tabular*}
\end{table}

\begin{table}[!t]
\centering
\caption{Per category Boundary SAD on the ToonOut test split. The baseline column is BiRefNet-lite.}
\label{tab:persec}
\small
\setlength{\tabcolsep}{3.5pt}
\begin{tabular*}{\columnwidth}{@{\extracolsep{\fill}}lccccc@{}}
\toprule
Category & BiRefNet-lite & $\rho{=}0$ & $\rho{=}10\%$ & $\rho{=}20\%$ \\
\midrule
action           & 0.2383 & 0.2275 & 0.1833 & 0.1518 \\
emotion          & 0.0903 & 0.1445 & 0.1305 & 0.1193 \\
factory images   & 0.1819 & 0.2196 & 0.1604 & 0.1387 \\
items            & 0.1896 & 0.2355 & 0.1908 & 0.1679 \\
pose             & 0.1464 & 0.1956 & 0.1559 & 0.1395 \\
reference images & 0.3250 & 0.2373 & 0.1907 & 0.1776 \\
\bottomrule
\end{tabular*}
\end{table}

\subsection{Per-category analysis}

Table~\ref{tab:persec} reports B-SAD across the six categories of
ToonOut.
At $\rho{=}20\%$, our method outperforms BiRefNet-lite at a
resolution of $1024 \times 1024$ in five of the six categories.
The only exception is the emotion category ($0.1193$ vs.\ $0.0903$),
where the limited input resolution of the contour estimation network
may restrict its ability to capture fine structures.
The largest improvements are observed in the reference images
($0.1776$ vs.\ $0.3250$) and action ($0.1518$ vs.\ $0.2383$)
categories.
At $\rho{=}10\%$, our method outperforms BiRefNet-lite in three
categories (action, factory images, and reference images), achieves
comparable performance in items ($0.1908$ vs.\ $0.1896$) and pose
($0.1559$ vs.\ $0.1464$), and underperforms in emotion.

% ---------------------------------------------------------------------------
\section{Conclusion}
\label{sec:concl}

In this paper, we proposed AniRefine, an efficient approach to anime
matting motivated by the intrinsic relationship between contour
geometry and pixel coverage.
Our empirical analysis shows that anime alpha can be largely
characterised by a binary silhouette with a $2.4$-pixel coverage
transition governed by the signed distance to the contour
(stratified $R^2 = 0.92$).
Based on this finding, AniRefine formulates anime matting as contour
estimation followed by analytic coverage rendering and selectively
refines uncertain regions under a prescribed coverage budget.
On ToonOut, AniRefine achieves the best Boundary SAD, Boundary IoU,
and MAD among all compared methods with only $5.16$ M parameters,
requiring $0.61$ times the computational cost of BiRefNet-lite.
Future work will investigate the applicability of the observed
coverage relationship to animation videos and explore more
efficient refinement strategies.

\bibliographystyle{IEEEtran}
\bibliography{references}

@article{birefnet2024,
  title     = {Bilateral Reference for High-Resolution Dichotomous Image Segmentation},
  author    = {Zheng, Peng and Gao, Dehong and Fan, Deng-Ping and Liu, Li and Laaksonen, Jorma and Ouyang, Wanli and Sebe, Nicu},
  journal   = {CAAI Artificial Intelligence Research},
  volume    = {3},
  pages     = {9150038},
  year      = {2024},
  doi       = {10.26599/AIR.2024.9150038},
  publisher = {Tsinghua University Press}
}

@inproceedings{dis2022,
  title     = {Highly Accurate Dichotomous Image Segmentation},
  author    = {Qin, Xuebin and Dai, Hang and Hu, Xiaodong and Fan, Deng-Ping and Shao, Ling and Van Gool, Luc},
  booktitle = {Proc. European Conf. Computer Vision (ECCV)},
  year      = {2022}
}

@article{u2net2020,
  title     = {{U2-Net}: Going Deeper with Nested {U}-Structure for Salient Object Detection},
  author    = {Qin, Xuebin and Zhang, Zichen and Huang, Chenyang and Dehghan, Masood and Zaiane, Osmar R. and Jagersand, Martin},
  journal   = {Pattern Recognition},
  volume    = {106},
  pages     = {107404},
  year      = {2020},
  doi       = {10.1016/j.patcog.2020.107404},
  publisher = {Elsevier BV}
}

@article{modnet2020,
  title   = {Is a Green Screen Really Necessary for Real-Time Portrait Matting?},
  author  = {Ke, Zhanghan and Li, Kaican and Zhou, Yurou and Wu, Qi and Mao, Xiaoyong and Yan, Qiong and Lau, Rynson W. H.},
  journal = {arXiv preprint arXiv:2011.11961},
  year    = {2020}
}

@inproceedings{rvm2022,
  title     = {Robust High-Resolution Video Matting with Temporal Guidance},
  author    = {Lin, Shanchuan and Yang, Linjie and Saleemi, Imran and Sengupta, Soumyadip},
  booktitle = {Proc. IEEE/CVF Winter Conf. Applications of Computer Vision (WACV)},
  pages     = {3132--3141},
  year      = {2022},
  doi       = {10.1109/WACV51458.2022.00319},
  publisher = {IEEE}
}

@misc{toonout2025,
  title        = {{ToonOut}: Fine-tuned Background Removal for Anime Characters},
  author       = {Muratori, Matteo and Seytre, Jo{\"e}l},
  howpublished = {arXiv preprint arXiv:2509.06839},
  year         = {2025},
  doi          = {10.48550/arXiv.2509.06839}
}

@article{vitmatte2023,
  title   = {{ViTMatte}: Boosting Image Matting with Pretrained Plain Vision Transformers},
  author  = {Yao, Jingfeng and Wang, Xinggang and Yang, Shusheng and Wang, Baoyuan},
  journal = {arXiv preprint arXiv:2305.15272},
  year    = {2023}
}

@article{levin2008closed,
  title   = {A Closed-Form Solution to Natural Image Matting},
  author  = {Levin, Anat and Lischinski, Dani and Weiss, Yair},
  journal = {IEEE Trans. Pattern Analysis and Machine Intelligence},
  volume  = {30},
  number  = {2},
  pages   = {228--242},
  year    = {2008}
}

@inproceedings{deepmatting2017,
  title     = {Deep Image Matting},
  author    = {Xu, Ning and Price, Brian and Cohen, Scott and Huang, Thomas},
  booktitle = {Proc. IEEE Conf. Computer Vision and Pattern Recognition (CVPR)},
  pages     = {311--320},
  year      = {2017},
  doi       = {10.1109/CVPR.2017.41},
  publisher = {IEEE}
}

@article{fbamatting2020,
  title   = {F, B, Alpha Matting},
  author  = {Forte, Marco and Piti{\'e}, Franck},
  journal = {arXiv preprint arXiv:2003.07711},
  year    = {2020}
}

@misc{ben2025,
  title        = {{BEN}: Using Confidence-Guided Matting for Dichotomous Image Segmentation},
  author       = {Meyer, Maxwell and Spruyt, Jack},
  howpublished = {arXiv preprint arXiv:2501.06230},
  year         = {2025}
}

@inproceedings{pam2025,
  title     = {Path-Adaptive Matting for Efficient Inference Under Various Computational Cost Constraints},
  author    = {Liu, Qinglin and Li, Zonglin and Lv, Xiaoqian and Sun, Xin and Li, Ru and Zhang, Shengping},
  booktitle = {Proc. AAAI Conf. Artificial Intelligence (AAAI)},
  year      = {2025}
}

@article{p3m2022,
  title   = {Bridging Composite and Real: Towards End-to-end Deep Image Matting},
  author  = {Li, Jizhizi and Zhang, Jing and Maybank, Stephen J. and Tao, Dacheng},
  journal = {International Journal of Computer Vision},
  volume  = {130},
  number  = {2},
  pages   = {246--266},
  year    = {2022}
}

@misc{skytnt,
  title        = {Anime Segmentation: High-Accuracy Segmentation for Anime Characters},
  author       = {{SkyTNT}},
  howpublished = {\url{https://github.com/SkyTNT/anime-segmentation}},
  year         = {2022}
}

@misc{toonoutdata2025,
  title        = {{ToonOut} Dataset: 1,228 Annotated Anime-Style Images for Background Removal},
  author       = {Muratori, Matteo and Seytre, Jo{\"e}l and Aubourg, Gabriel},
  howpublished = {Hugging Face dataset, CC-BY 4.0},
  year         = {2025}
}

@inproceedings{indexnet2019,
  title     = {Indices Matter: Learning to Index for Deep Image Matting},
  author    = {Lu, Hao and Dai, Yutong and Shen, Chunhua and Xu, Songcen},
  booktitle = {Proc. IEEE/CVF Int. Conf. Computer Vision (ICCV)},
  year      = {2019}
}

@inproceedings{gca2020,
  title     = {Natural Image Matting via Guided Contextual Attention},
  author    = {Li, Yaoyi and Lu, Hongtao},
  booktitle = {Proc. AAAI Conf. Artificial Intelligence (AAAI)},
  year      = {2020}
}

@article{ppmatting2022,
  title   = {{PP-Matting}: High-Accuracy Natural Image Matting},
  author  = {Chen, Guowei and Liu, Yi and Wang, Jian and Peng, Juncai and Hao, Yuying and Chu, Lutao and Tang, Shiyu and Wu, Zewu and Chen, Zeyu and Yu, Zhiliang and Du, Yuning and Dang, Qingqing and Hu, Xiaoguang and Yu, Dianhai},
  journal = {arXiv preprint arXiv:2204.09433},
  year    = {2022},
  doi     = {10.48550/arXiv.2204.09433}
}

@inproceedings{bgmatting2020,
  title     = {Background Matting: The World is Your Green Screen},
  author    = {Sengupta, Soumyadip and Jayaram, Vivek and Curless, Brian and Seitz, Steven M. and Kemelmacher-Shlizerman, Ira},
  booktitle = {Proc. IEEE/CVF Conf. Computer Vision and Pattern Recognition (CVPR)},
  pages     = {2288--2297},
  year      = {2020},
  doi       = {10.1109/CVPR42600.2020.00236},
  publisher = {IEEE}
}

@article{guidedfilter2013,
  title   = {Guided Image Filtering},
  author  = {He, Kaiming and Sun, Jian and Tang, Xiaoou},
  journal = {IEEE Trans. Pattern Analysis and Machine Intelligence},
  volume  = {35},
  number  = {6},
  pages   = {1397--1409},
  year    = {2013}
}

@inproceedings{sam2023,
  title     = {Segment Anything},
  author    = {Kirillov, Alexander and Mintun, Eric and Ravi, Nikhila and Mao, Hanzi and Rolland, Chloe and Gustafson, Laura and Xiao, Tete and Whitehead, Spencer and Berg, Alexander C. and Lo, Wan-Yen and Doll{\'a}r, Piotr and Girshick, Ross},
  booktitle = {Proc. IEEE/CVF Int. Conf. Computer Vision (ICCV)},
  year      = {2023}
}
\end{document}